\documentclass{article}

\usepackage{arxiv}
\usepackage[utf8]{inputenc}
\usepackage[T1]{fontenc}
\usepackage{microtype}
\usepackage{graphicx}
\usepackage{subcaption}
\usepackage{booktabs}
\usepackage{multirow}
\usepackage{amsmath,amssymb}
\usepackage{xcolor}
\usepackage{enumitem}
\usepackage[square]{natbib}
\usepackage{hyperref}
\hypersetup{colorlinks=true,linkcolor=black,citecolor=black,urlcolor=blue!50!black}
\newcommand{\bench}{\textsc{matplotgym}}

\setlist{nosep,leftmargin=1.5em}

\title{matplotgym: A Benchmark for Reproducing Published Scientific Figures from Their Underlying Data}
\renewcommand{\shorttitle}{matplotgym}

\author{
Anu Vellore \\ Tuva AI \And
Samsara Durvasula \\ Tuva AI \And
Vamsi Varanasi\textsuperscript{*} \\ Tuva AI
}
\date{}

\begin{document}
\maketitle
{\renewcommand{\thefootnote}{\fnsymbol{footnote}} \setcounter{footnote}{1} \footnotetext{Corresponding author: \texttt{vamsi@tuva.ai}. Tuva AI, New York, NY.}}

\begin{abstract}
Language models show increasing capability for scientific reasoning yet struggle to turn results into publication-quality figures. Doing so requires deciding which data to show, how to aggregate them, and how to structure comparisons to clearly communicate a scientific claim. We introduce \bench{}, a benchmark of 668 figure-reproduction tasks drawn from 265 published papers across 11 scientific fields, each built from a paper whose authors released both data and the plotting code for the paper's published figures. Given raw data and a claim from the paper, a model must decide how best to visualize the data to support that claim, then write and run the plotting code in a sandboxed environment. We score each figure from 0 to 100 on how well it reproduces the published figure's analytical and visual decisions, using six weighted, deterministic checks with no model in the scoring path. We describe the full curation pipeline, which filters over 70{,}000 candidate papers through license, execution and quality gates that confirm every task is solvable, free of answer leakage and able to separate strong attempts from weak ones. We also detail how each figure's rubric is derived from the decisions its authors made, and how a subset of tasks and the rubric weights were reviewed with the papers' original authors. Across nine frontier and open-weight models, the strongest, GPT-6 Astra, achieves a mean score of 58.0 out of 100, and no model reliably reproduces more than 5.1\% of tasks. Choosing the wrong data accounts for 43\% of lost score, more than any other cause. These results suggest that even when given a conclusion, frontier models struggle to understand scientific data well enough to represent it.
\end{abstract}

\section{Introduction}
\label{sec:intro}

A scientific figure records a sequence of analytical decisions. The author chooses which subset of the data supports the claim, how to aggregate it, which variable goes on which axis, and whether a reader needs error bars or a reference line to judge it. A figure drawn from the wrong subset of the data can be well
formatted and readable and still support a different claim. A
figure drawn from the right data can still obscure the claim if it is encoded poorly, for example, by splitting a comparison across separate panels or stacking bars that should be compared side by side. Making these decisions well requires understanding the context behind the data, so they are a direct test of whether a model understands the science it is plotting.

Existing evaluations of figure generation do not directly test these decisions. Chart-to-code benchmarks give the model the target image and ask it to reproduce the rendering \citep{wu2024plot2code,shi2025chartmimic}. Natural-language-to-visualization benchmarks state the query precisely enough that the encoding is largely determined by the instruction \citep{luo2021nvbench,chen2024viseval}. Scientific plotting benchmarks often score with a vision-language judge that compares images \citep{yang2024matplotagent}. In each case the analytical decisions are either specified in the prompt or not separately measured.

\begin{figure}[t]
\centering
\begin{subfigure}[t]{0.49\textwidth}\centering
  \includegraphics[width=\linewidth]{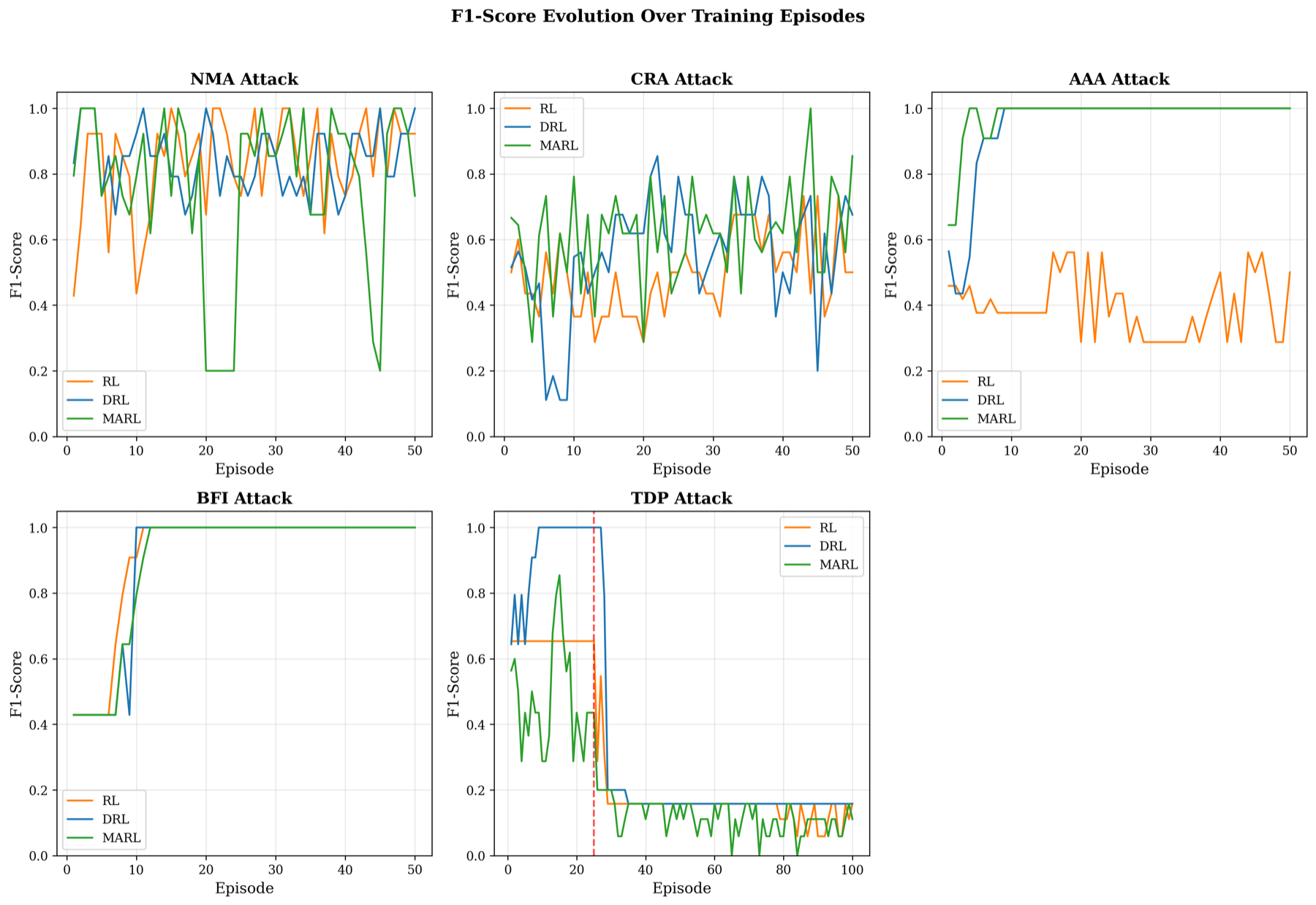}
  \caption{Reference: the authors' code, run unmodified. 100.}
\end{subfigure}\hfill
\begin{subfigure}[t]{0.49\textwidth}\centering
  \includegraphics[width=\linewidth]{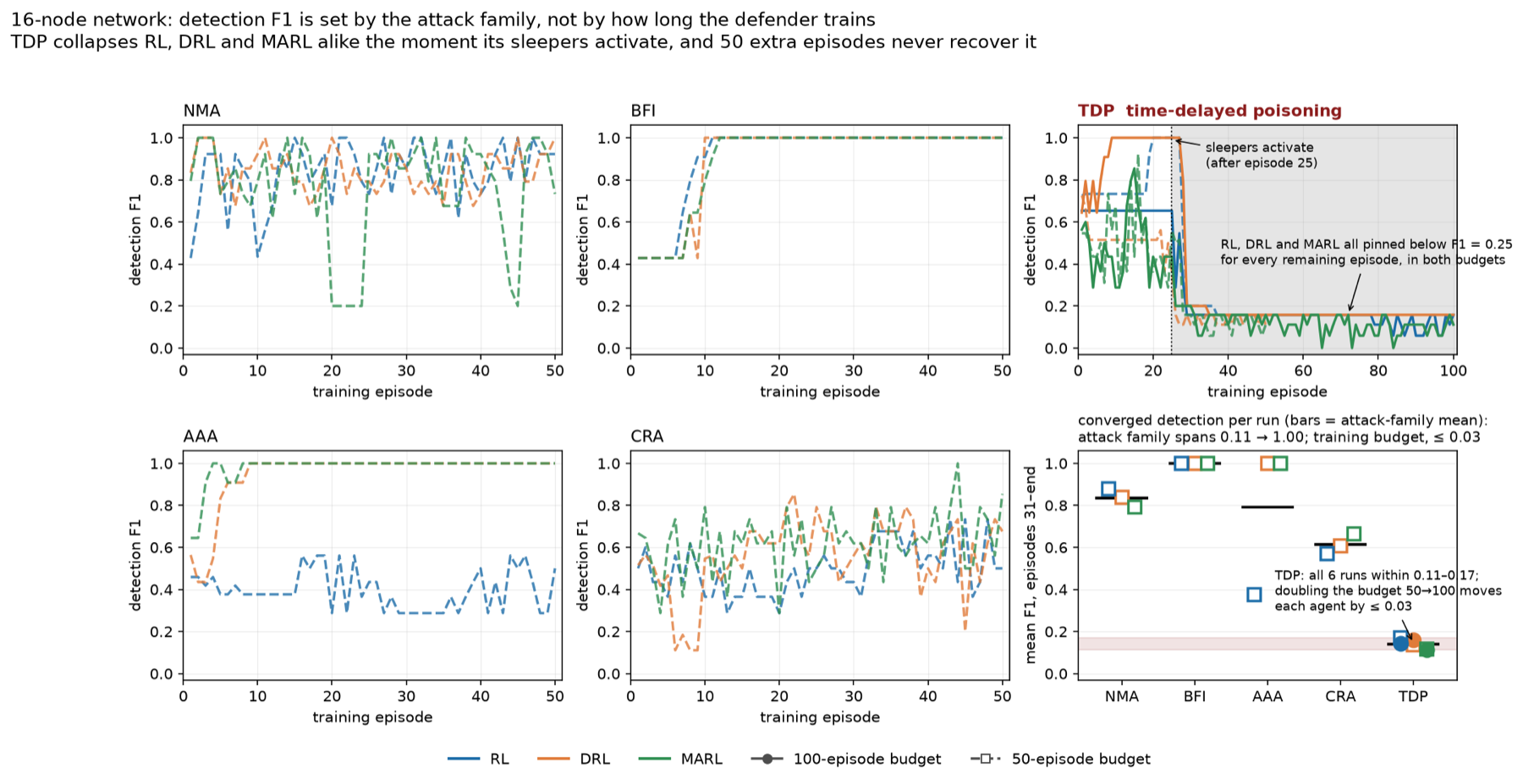}
  \caption{Claude Opus 5: 90.7. Adds a summary panel and the 50-episode poisoning runs.}
\end{subfigure}\\[4pt]
\begin{subfigure}[t]{0.49\textwidth}\centering
  \includegraphics[width=\linewidth]{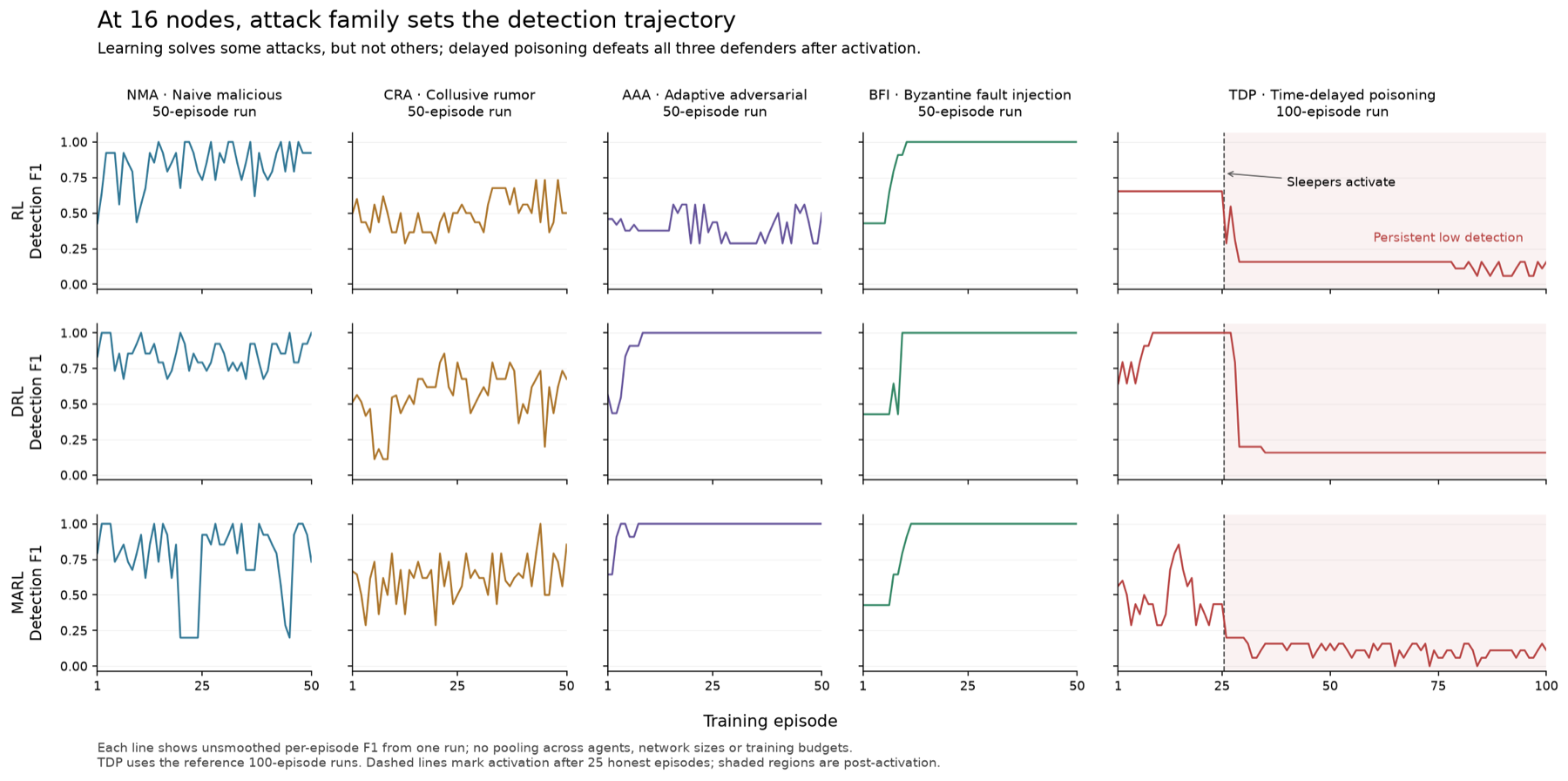}
  \caption{GPT-6 Astra: 82.6. Exactly the right data, split into 15 one-line panels with a shared $y$-axis.}
\end{subfigure}\hfill
\begin{subfigure}[t]{0.49\textwidth}\centering
  \includegraphics[width=\linewidth]{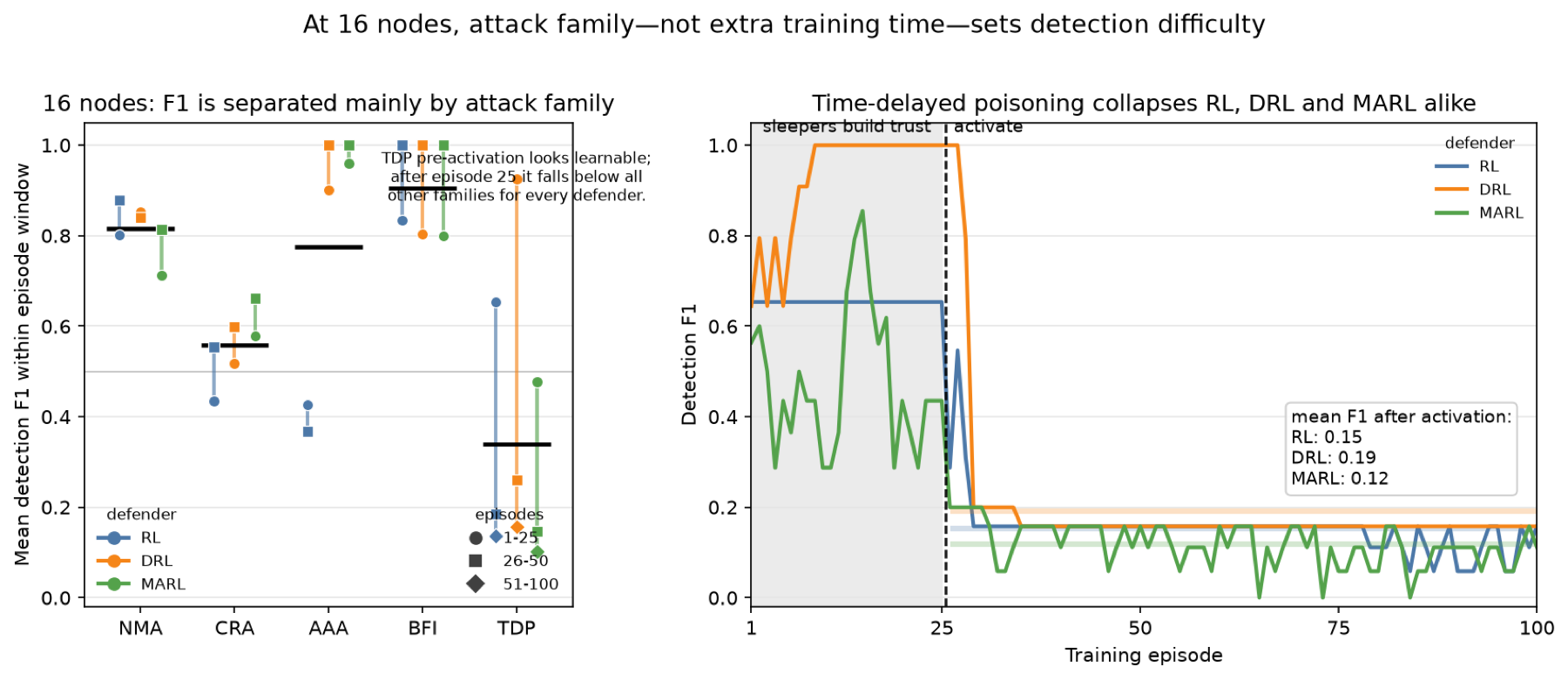}
  \caption{GPT-5.5: 56.3. Reduces four of five attack families to window averages.}
\end{subfigure}
\caption{One task, \texttt{blockchain\_iot\_trust/f1\_evolution} (arXiv 2512.22860, MIT). Claim: \emph{``At 16 nodes, detection depends far more on the attack family than on training time; time-delayed poisoning collapses RL, DRL and MARL alike once its sleepers activate.''} The data holds 36 runs at two network sizes and two training budgets. The claim does not say to keep only the 16-node runs, to keep per-episode trajectories rather than averages, or to give each attack family its own panel; those are among the decisions scored. Each model panel is that model's median attempt, re-run from its submitted script. Titles, colours, annotations and shading are never scored. Component scores are in Table~\ref{tab:example}.}
\label{fig:example}
\end{figure}

\bench{} withholds the specification. The agent receives the authors' released data, including columns and runs the figure does not use, and a one-sentence claim that names the conditions and quantities at issue but not how to plot them. The model must make the analytical decisions itself, and those decisions are what we score. Figure~\ref{fig:example} shows one task: its claim, the authors' figure and three model attempts.

Our contributions:
\begin{itemize}
\item \textbf{A benchmark of 668 tasks from 265 papers in 11 fields}, each grounded in a figure produced by the authors' own unmodified plotting code on their released data (\S\ref{sec:task}).
\item \textbf{A curation pipeline} that filters over 70{,}000 candidate papers down to tasks that can be solved, do not leak their answers and separate strong attempts from weak ones (\S\ref{sec:curation}, \S\ref{sec:qa}).
\item \textbf{A deterministic scorer that ignores style.} It reduces the submitted figure and the authors' figure to structured descriptions and compares them on six analytical decisions (\S\ref{sec:scoring}). We also check that the score cannot be earned by reading the answer, tampering with the scorer or submitting a non-answer (\S\ref{sec:validity}).
\item \textbf{An evaluation of nine models}, three attempts per task, with per-field, per-component and cost breakdowns and an analysis of where scores are lost (\S\ref{sec:results}).
\end{itemize}

\section{Related Work}
\label{sec:related}

\paragraph{Chart and plot generation.} Existing benchmarks commonly condition figure generation on detailed plotting instructions, reference images, or natural-language queries. MatPlotBench \citep{yang2024matplotagent} pairs 100 detailed plotting instructions, adapted from the Matplotlib and OriginLab galleries, with ground-truth figures, and scores outputs with a vision-language judge. Plot2Code \citep{wu2024plot2code} and ChartMimic \citep{shi2025chartmimic} condition code generation on a reference chart image; ChartMimic also includes adapting the reference design to new data. All three provide the visual design, through the instruction or the reference image, rather than requiring models to select it from a scientific claim. nvBench \citep{luo2021nvbench} and VisEval \citep{chen2024viseval} translate natural-language queries over tables into visualizations. VisEval allows alternative visual encodings and combines programmatic checks of plotted data and chart properties with model-based readability evaluation, but both benchmarks evaluate against query requirements rather than a scientific claim. Our benchmark combines references generated by the original authors' code, claim-based prompts, and programmatic scoring of analytical and structural decisions.

\paragraph{Scientific and data-science agents.} DS-1000 \citep{lai2023ds1000} tests data-science code generation across seven Python libraries. Its Matplotlib problems test implementation of specified plotting requirements, using reference-image comparisons and checks of figure-object properties, rather than selection of a visualization from a scientific claim. ScienceAgentBench \citep{chen2025scienceagentbench} extracts 102 tasks from 44 publications and validates them with subject-matter experts. It evaluates a broad range of scientific programming tasks, including visualization, using a VLM judge for figure outputs and expert-refined rubrics for finer-grained assessment. \bench{} instead focuses specifically on choosing how to visualize data given a scientific claim: models receive neither the target figure nor an explicit plotting specification, and a deterministic scorer separately measures agreement with the original authors' analytical and structural decisions. CORE-Bench \citep{siegel2024corebench} tests computational reproduction using provided code and data, while PaperBench \citep{starace2025paperbench} tests replication of research papers from scratch. \bench{} isolates figure generation within this broader workflow.

\paragraph{Graphical perception.} Work on graphical perception \citep{cleveland1984graphical} and data presentation \citep{tufte1983visual,weissgerber2015beyond} shows that encoding and aggregation choices affect what readers can infer. The grammar of graphics \citep{wilkinson2005grammar} describes figures through components including data, statistical transformations, geometry, aesthetics, facets, and scales. Our scoring categories are informed by this component-based view of graphics.

\paragraph{Model-based evaluation.} LLM judges are used to evaluate open-ended text outputs \citep{zheng2023judging}, and VLM judges have been used to evaluate generated figures \citep{yang2024matplotagent,wu2024plot2code}. We evaluated three VLM judge designs against our programmatic scorer. The two reference-free variants showed weak discrimination, while a reference-informed variant performed substantially better (\S\ref{sec:judge}); the released scorer uses no model-based judging.

\section{Task Definition}
\label{sec:task}

\paragraph{Reproducing decisions, not renderings.} A model reproduces a figure when it makes the analytical decisions the authors made: the same data, aggregation, encoding, panel structure, scales and overlays. It does not need to match the authors' visual rendering. Two figures that differ in every stylistic respect score the same if they plot the same data the same way (\S\ref{sec:scoring}).

\paragraph{Inputs.} Each task gives the agent (i) the claim, (ii) a working directory containing the data files as the authors released them, (iii) \texttt{data/SCHEMA.md}, which defines every column, unit and value, (iv) a one-line \texttt{make\_figure.py} stub that loads the table and saves a figure, and (v) a listing of the working directory. It never receives the reference spec (a structured description of the authors' figure, listing its panels, plotted values, scales and overlays, which the scorer compares against; \S\ref{sec:scoring}), the authors' plotting code, the published
figure, or the list of decisions the task exercises.

\paragraph{The claim.} The claim is one sentence, written from the data, that states what the published figure shows. It names the conditions compared and the quantities at issue, and it never names a chart type, an axis assignment or an aggregation, because those are the decisions under test.

\paragraph{Raw data, not answers.} The workspace contains rows as released, including columns and values the figure does not use. In Figure~\ref{fig:example} the table holds 2{,}100 episodes from 36 runs; the figure uses 15 of them. A gate (\S\ref{sec:qa}) blocks any task whose files contain a pre-aggregated table, a column named after the conclusion, or a header that describes the comparison. This ensures the decisions on which subset of the data to plot and how to aggregate it are part of the task.

\paragraph{Agent interface.} The agent takes one action per turn as a fenced block: \texttt{bash} runs a shell command, \texttt{python} runs a throwaway script, \texttt{write <path>} writes a file, and \texttt{done} ends the episode. Python has numpy, pandas and matplotlib. The budget is 14 turns and 120 seconds per command. The protocol is plain text and identical for every model; native tool calling is off for all of them, so no provider's tool format confers an advantage. The interpreter the agent uses is the one that runs its script for scoring.

\paragraph{Submission.} Only \texttt{make\_figure.py} is scored. When the episode ends, the harness re-runs it in a fresh process and scores the matplotlib figure object it builds. The image the agent saved is never inspected, and the agent sees no score during the episode.

\paragraph{Solved.}\label{sec:solve} A task counts as solved for a model when all three of its attempts score 95 or above, the threshold that a figure making all of the authors' decisions clears.

\paragraph{Contents of a task.} A released task consists of \texttt{workspace/} (what the agent sees), \texttt{task.yaml} (the claim, provenance, license and the curator's notes on which decisions the task exercises) and \texttt{reference\_spec.json} (the authors' figure as a structured spec, used only by the grader). Appendix~\ref{app:anatomy} lists one task file by file.

\section{Curation Pipeline}
\label{sec:curation}

\subsection{Finding usable papers}
\label{sec:harvest}

\begin{figure}[t]
\centering
\includegraphics[width=\textwidth]{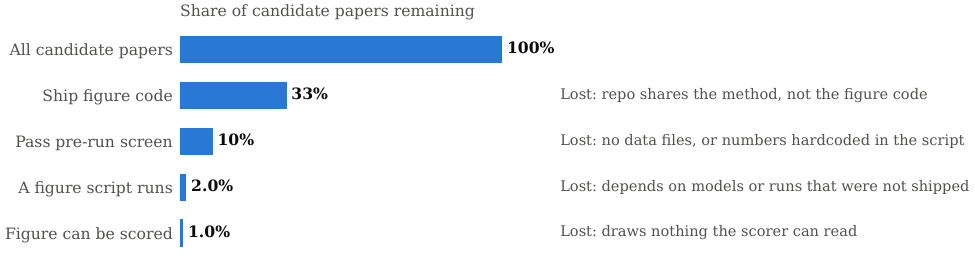}
\caption{Harvest attrition. Each bar is the share of all candidate papers still remaining after that stage, with the main reason papers were lost at it. About 1\% of candidates end with a figure the scorer can read.}
\label{fig:funnel}
\end{figure}

Papers that are usable for this benchmark must publish both their analysis code and the data that code reads. This combination is rare, and finding it is the bottleneck: about 1\% of candidate papers yield a repository worth curating. Figure~\ref{fig:funnel} shows how many candidates remain after each stage, and the paragraphs below describe each one.

\paragraph{Candidates.} A candidate is a paper that names a code repository. Candidates come from three sources: arXiv listings whose text names a repository, PubMed Central full text, and GitHub searches for figure-script filenames.

\paragraph{License gate.} A task redistributes material derived from the authors' repository, so we include only repositories under permissive licenses (MIT, Apache, BSD, CC0 and similar). Repositories with no license file, or with copyleft or non-commercial terms, are excluded. The gate runs immediately after cloning. At release we re-check the license of each task's shipped files against the upstream terms, so every task in the benchmark carries one of these permissive licenses.

\paragraph{Figure code.} We search every \texttt{.py} file in the repository for calls that save or show a figure. About two thirds of candidates have none: they release the method (a model, a solver, a package) but not the code that drew the paper's figures. This is the largest single reason papers are dropped.

\paragraph{Pre-run screen.} Before spending compute, a cheap screen on the file listing keeps a repository if it has a figure-named script or at least five data files. On a calibration sample, repositories that eventually produced a usable task had a figure-named script 62\% of the time, against 7\% for those that did not, and shipped five or more data files 88\% of the time, against 32\%. The screen also drops repositories whose figure scripts hardcode their numbers instead of loading them, and repositories with no paper text to take captions from. About 30\% of repositories with figure code pass.

\paragraph{Execution.} Up to four candidate scripts per repository run in a sandbox with no network, 4\,GB of memory, 2 CPUs and a wall-clock cap. Only about one in five screened repositories has a script that runs. Most failures are scripts that error outright; smaller shares read data files that were never shipped or require undocumented command-line arguments. The common cause is an upstream computation the authors ran elsewhere, such as a trained model, a long simulation or a cluster job.

\paragraph{Parseable figure.} About half of the scripts that run produce a figure that can be converted into a structured description. The rest draw nothing, or draw something the scorer cannot read. Passing this step makes a repository worth curating; it does not yet yield a task.

\subsection{Constructing a task}
\label{sec:construct}

Task construction is performed by an agent (Claude Sonnet 5 at high reasoning effort) following a written prompt that walks it through seven steps. The part of the prompt that defines what a valid task looks like is shared, word for word, with the verifier used in validation (\S\ref{sec:qa}), so the standard a task is built to and the standard it is checked against are the same:
\begin{enumerate}
\item \textbf{Vendor.} Clone the authors' repository at a pinned commit and fetch the paper source.
\item \textbf{Select.} Decide which published figures are reproducible. Reject figures generated from inline data, schematics rather than results, figures whose source is already summarized, and figures absent from the paper. Most repositories yield far fewer tasks than their figure count suggests.
\item \textbf{Scaffold.} Lay out the task's paths and tie it to a specific published panel.
\item \textbf{Extract.} Lift the authors' plotting block verbatim as the reference. It is not tidied or reimplemented: the reference must encode the authors' decisions, or the task scores conformity to ours. Build the workspace table from raw rows, because the aggregation is one of the decisions scored.
\item \textbf{Claim.} Write the one-sentence claim from the data. This step required the most iteration, and it is where many poorly scoped tasks were filtered out (\S\ref{sec:qa}).
\item \textbf{Check.} Run the gates, then the measured suite; fix and re-measure for up to three rounds.
\item \textbf{Publish.} Publish to the destination the suite's verdict names, or discard.
\end{enumerate}
A productive session yields about three tasks in roughly 30 minutes; about half of all sessions yield none. The authors' plotting code is used during curation only to produce the reference spec; it is not shipped with the task.

\section{Task Validation}
\label{sec:qa}

A benchmark score is only meaningful if every task can be solved, does not give away its answer, and can tell a strong attempt from a weak one. Validation checks each of these before a task is published. It has two layers. The deterministic gates are quick static checks that run on every edit while a task is being built. The measured suite is slower and costly because it scores real figures and real model attempts. 

\subsection{Deterministic gates}
Five checks run in seconds with no model calls. A failure blocks the task.
\begin{enumerate}
\item \textbf{Tied to a published figure} (\texttt{check\_panel}). The task must name a specific figure or panel that exists in the paper and matches. Without this a task can drift into reproducing something the paper never published, and the reference cannot be verified against its source.
\item \textbf{Claim numbers exist} (\texttt{check\_claim}). Every number the claim quotes must be reachable in the workspace data; a claim citing a value absent from the shipped rows asks the agent to invent it.
\item \textbf{Claim assertions hold} (\texttt{check\_assertions}). Universals (``all,'' ``every''), directions (``increases with''), extrema, comparatives, convergence claims and proportions are each checked against the data. The tool prints the evidence for each assertion rather than deciding alone, so a reviewer can see why a claim passed.
\item \textbf{No leakage} (\texttt{scrub --audit}). Everything the agent can see is scanned for anything that gives the figure away: a column named after the conclusion, a pre-aggregated table, a filename or header that describes the comparison, a stray note.
\item \textbf{Solvable and failable} (\texttt{episode --submission}). A figure that makes all of the authors' decisions must score at least 95, and at least two deliberately degraded versions must score clearly lower, together exercising every decision the task claims to test.
\end{enumerate}

\subsection{Measured suite}
Six checks answer questions static analysis cannot. Three are free; three spend seven real episodes between them, about ten minutes and under \$1 per task at API prices.\footnote{Two oracle episodes on Claude Opus 5 at a measured \$0.24 each, and five blind episodes on Claude Sonnet 5 at an estimated \$0.07 each.}
\begin{itemize}
\item \textbf{Reference self-consistency} (free). The reference scored against itself must score perfectly. Running it across the corpus let us find and close gaps in the scoring harness itself; one reference, for example, failed because of how empty bar heights were compared. 
\item \textbf{Leakage} (free). This check is a more in-depth search for anything in the task that gives away the answer. It makes four static passes: a token scan of every agent-visible artifact for the answer, a comparison of the columns the reference derives against those shipped, a lint on filenames and headers, and a check for claims that enumerate their own answer. Run over the whole corpus, it closed 33 real leaks. The column comparison also catches the opposite problem: a workspace that ships less data than the reference uses, which lowers every score and makes a broken task look like a hard one.
\item \textbf{Degenerate floor} (free). We build lazy figures (plot every column, plot nothing, plot the corpus's most common chart on the first two numeric columns) and take the best score any reaches. A task fails if that floor reaches the range frontier models score, since it can then no longer tell a non-answer from analysis.
\item \textbf{Oracle ceiling} (2 episodes). A strong model is given the reference's decisions (which rows, which chart, which panels) and asked to draw the figure. If it cannot reach the solve threshold of 95, the task is unsatisfiable: even a correct figure cannot earn full credit, so the task understates every model's score. Unlike the curator's faithful figure in the gates, which is written with the original code at hand, the oracle works only from what the task ships, so this check also catches a workspace that lacks data the reference needs.
\item \textbf{Score response} (5 episodes). Five independent blind attempts. If genuinely different figures all receive effectively one score, the task is not strong at separating models. A flat score also calls the task itself into question: either the scorer is insensitive to the decisions the task is meant to test, or the task leaves no headroom between a weak attempt and a strong one.
\item \textbf{Component variance} (shares the five episodes above). A decision that applies to the task but never varies across attempts adds a fixed offset and shrinks the spread of the decisions that do vary. We use it as a diagnostic rather than a filter: it records which decisions actually vary on each task, which shows how the corpus spreads its difficulty across the six decisions.
\end{itemize}

\subsection{Attrition}
We measured the cycle on a sample of 80 curated tasks taken through the full loop: 47 (59\%) published, 21 (26\%) dropped, 9 (11\%) sent to a human for manual review, and 3 (4\%) needed a re-run. Two-thirds of the drops were tasks whose score did not respond to different attempts. A task needs up to 21 paid episodes over three rounds (\$0.83--2.50); most settle in fewer. 

\subsection{Expert review}
\label{sec:experts}
The gates check that a task is solvable, discriminating and free of leaks. They cannot check that a claim is faithful to the paper, or that the scorer weighs mistakes the way a scientist would. For a selected set of tasks, we meet with the papers' authors, who are compensated under a feedback agreement, and run a three-part review:
\begin{enumerate}
\item \textbf{Claims.} Each author reads the claim for every task from their paper next to the figure it describes and checks that it accurately describes what the figure shows.
\item \textbf{Component weights.} We show each author versions of their own figure with one decision changed (a different chart type, a missing error bar, a log axis where they used linear) and ask whether each version is still acceptable, acceptable but not ideal, or wrong. How strongly each kind of change moves their judgment informs the weight of that component.
\item \textbf{Inter-expert agreement.} Each expert also rates a shared set of model-drawn figures from other tasks, given each task's claim, on the same three-level scale, so we can measure how far experts agree on which changes matter.
\end{enumerate}

\paragraph{Results.} Three authors have completed the review.
\begin{itemize}
\item \textbf{Claims.} 13 of 15 claims were confirmed as written. The two that were not were overstatements rather than errors: each generalized a trend to ``most'' cases where the figure supports it for some. No claim was judged to incorrectly describe its figure. Both were reworded before release.
\item \textbf{Component weights.} The authors' judgments ranked the components in the same order as the rubric. Every change to the plotted values and every change to the encoding (joining discrete points into a line, or breaking a line into points) was rated wrong. Data selection and encoding carry the two largest weights in the rubric, and the ratings support that. We made no changes to the weights.
\item \textbf{Inter-expert agreement.} On figures from papers other than their own, experts rarely agreed. Two experts were given the same 16 model-drawn figures; of the 14 both rated, they gave the same rating to 6, opposite ratings (acceptable against wrong) to 5, and ratings one step apart to the remaining 3 (Cohen's $\kappa \approx 0.04$ on this small sample). The sharpest split was over error bars that a model added where the authors had drawn none: on both figures where this happened, one expert rated the addition wrong as unsupported by the data shown, and the other rated it acceptable as an improvement. Both experts noted that they lacked the paper's context to judge.
\end{itemize}
Authors judging their own figures agree with the rubric on which mistakes are serious, while experts judging an unfamiliar figure often disagree with each other. Without a shared outside standard, the authors' published decisions are the most defensible reference available.

\paragraph{Potential future revisions.} The reviews surfaced three adjustments with some support, but the sample is too small to act on them yet:
\begin{itemize}
\item \textbf{Overlays differ by role.} Removing a guide line or a divider was rated acceptable or a minor problem, but on model-drawn figures a missing fitted curve or mean line was rated wrong. Rather than reweighting overlays as a whole, the component could distinguish overlays that carry a result from those that only aid reading.
\item \textbf{Consistency across panels.} A scale change applied to one panel of a multi-panel figure was rated wrong, where the same change applied to every panel was rated a minor problem. The transforms component scores each panel's scale separately; it could additionally penalize breaking a convention shared across the authors' panels.
\item \textbf{Legends are not checked.} Most model-drawn figures one expert rated wrong were wrong because a legend, label or color did not match the data it described. The scorer ignores style by design, so a figure with correct data and a mislabeled legend scores well. A consistency check between legend entries and the series they name would catch this without scoring style.
\end{itemize}
One finding we do not intend to act on: an author preferred a log axis on their own figure where the published version used linear. The benchmark scores reproduction of the authors' published decisions, not improvements on them, so this departure is correctly penalized.

\section{Scoring}
\label{sec:scoring}

\subsection{Spec extraction}
Both the reference and the submission are reduced to a spec by walking the matplotlib figure object: panels and their grid positions, insets, marks and their kinds (line, bar, scatter, image, fill and so on), the values each mark plots, colour and size channels, axis scales and shared limits, and overlays (error bars, confidence bands, fitted and reference lines, significance marks). The spec records plotted values, not source columns, so any idiom that draws the same marks yields the same spec.

\subsection{Six decisions}
Table~\ref{tab:components} lists the six decisions and their weights. Each is scored in $[0,1]$. A task exercises only the decisions its reference figure makes; a decision it does not exercise is dropped and the remaining weights are renormalized, so the task score is
\begin{equation}
s = 100 \cdot \frac{\sum_{k \in E} w_k\, d_k}{\sum_{k \in E} w_k},
\end{equation}
where $E$ is the set of exercised decisions, $w_k$ the weight and $d_k$ the decision score. On a task with no overlays, for example, data selection counts for $0.37/0.85 \approx 44\%$ of the score. A script that crashes or draws nothing scores 0.

\begin{table}[t]
\centering\small
\caption{The six scored decisions.}
\label{tab:components}
\begin{tabular}{@{}lp{9cm}r@{}}
\toprule
& Measures & $w$ \\
\midrule
D1 Data selection & Each plotted series holds the authors' values: same rows, filter and aggregation & 0.37 \\
D2 Encoding & Chart type, variable on each axis, colour and size channels, category levels & 0.21 \\
D3 Overlays & Error bars, bands, fitted and reference lines, significance marks & 0.15 \\
D4 Panel structure & Panel count, how data is split across panels, insets & 0.10 \\
D5 Axis transforms & Log and symlog scales; shared axis limits & 0.10 \\
D6 Series coverage & Recall of the authors' series; precision against extras & 0.07 \\
\bottomrule
\end{tabular}
\end{table}

\paragraph{D1 Data selection.} Each submitted series is paired with a reference series. For each pair we compare the distribution of $x$ and $y$ values (mean, standard deviation, quantiles, point count) and, where both share an $x$-axis, the $y$ values aligned by $x$. Bars are paired by category, not position; an earlier version that paired by position cost a figure with every number right half its data score. Heatmaps and scalar fields are compared up to an affine change of scale and offset, so units do not matter where shape does.

\paragraph{D2 Encoding.} Mark chart type and axis roles (axis-variable mapping) for each paired series. Axis roles carry half of this component. Near-equivalent encodings earn partial credit: bars where the authors drew points, or a histogram drawn as bars, earn half on the chart-type signal rather than zero.

\paragraph{D3--D5.} Overlays are scored only on tasks where the authors drew them. Panel structure compares panel count, inset count and grid arrangement. Axis transforms compare each panel's scale and whether panels are tied to shared limits; it is scored only where the authors made one of these choices.

\paragraph{D6 Series coverage.} A series is the line, bars or points plotted for a single condition. This component checks that each series in the authors' figure appears in the submission. An extra series costs half as much as a missing one: a missing series removes part of the comparison the claim depends on, while an extra one leaves it intact. Because extras still cost something, a model cannot raise its score by plotting every column in the data.

\paragraph{What is excluded from the score.} Palette, fonts, figure size, tick placement, legend position, titles, annotations, resolution, series order and plotting idiom appear nowhere in the scoring code. The agent's instructions list both the decisions it is judged on and the ones it is not.

Table~\ref{tab:example} shows the scorer applied to the three model figures in Figure~\ref{fig:example}, and Appendix~\ref{app:rubric} explains each figure's score.

\begin{table}[t]
\centering\small
\caption{Component scores for the three model figures in Figure~\ref{fig:example}. The task exercises all six decisions.}
\label{tab:example}
\begin{tabular}{@{}lcccc@{}}
\toprule
Decision & $w$ & Opus 5 & Astra & GPT-5.5 \\
\midrule
D1 Data selection & 0.37 & 0.77 & 1.00 & 0.29 \\
D2 Encoding & 0.21 & 1.00 & 1.00 & 0.57 \\
D3 Overlays & 0.15 & 1.00 & 1.00 & 1.00 \\
D4 Panel structure & 0.10 & 1.00 & 0.26 & 0.21 \\
D5 Axis transforms & 0.10 & 1.00 & 0.00 & 1.00 \\
D6 Series coverage & 0.07 & 0.87 & 1.00 & 0.89 \\
\midrule
Score & & 90.7 & 82.6 & 56.3 \\
\bottomrule
\end{tabular}
\end{table}

\subsection{Fairness invariants}
An agent is charged only for a decision it could have made correctly from what it was given.
\begin{itemize}
\item \textbf{One mistake costs once.} The six decisions are scored independently, so a wrong choice is charged in the decision responsible.
\item \textbf{Only exercised decisions count.} A task with no error bars gives no credit for drawing none.
\item \textbf{Format slips are not failures.} The parser accepts a mislabelled code fence (e.g.\ \texttt{sh} for \texttt{bash}). A strict parser once cost one provider about 40\% of its turns, which measured formatting rather than judgment.
\item \textbf{One reminder to submit.} An agent that ends with the stub untouched is told once that only \texttt{make\_figure.py} is scored. The reminder says nothing about the figure, and its turn counts against the budget.
\item \textbf{Solving must be consistent.} All three attempts from the model must reach 95 for a task to be considered solved (\S\ref{sec:solve}).
\end{itemize}

\subsection{Model-based judges}
\label{sec:judge}
A common alternative for scoring in this task is to have a vision-language model (VLM) look at the figure and grade it. We tested three judge designs on the same submissions the programmatic scorer grades. Each judge returns a score, and we report its AUC: how well that score separates the figures the programmatic scorer rates high from those it rates low (0.5 is chance, 1.0 is perfect agreement). Because the programmatic score is the reference here, AUC measures agreement with it rather than correctness on its own; the failures below, however, are visible directly in the figures the judges rewarded.

\begin{table}[h]
\centering\small
\caption{Three VLM judge designs, scored on the same submissions as the programmatic scorer.}
\label{tab:judges}
\begin{tabular}{@{}p{4.3cm}p{3.6cm}cp{5.0cm}@{}}
\toprule
Judge & Sees & AUC & Outcome \\
\midrule
1. Does the figure support its claim? & Candidate figure and claim & 0.62 & Full marks to 62\% of figures the scorer placed under 25 \\
2. List defects first, then score on anchored bands & Candidate figure and claim & 0.57 & Stopped giving everything full marks, but rewarded tidy figures over correct ones \\
3. Compare against the reference & Candidate figure and a text description of the authors' figure & 0.94 & Agrees closely with the programmatic scorer \\
\bottomrule
\end{tabular}
\end{table}

\paragraph{Without the reference, a judge cannot see the decisions we score.} Judges~1 and~2 see only the candidate figure and the claim. A figure built from the wrong subset of runs, or one that averages away the trajectory the claim describes, can still look clean and still appear to support the claim; nothing in the image shows which rows the authors chose or how they aggregated them. Judge~1 therefore gave full marks to most of the figures the programmatic scorer scored under 25. Judge~2's defect list made it stricter, but its scores tracked how tidy a figure looked, which our scorer deliberately ignores, rather than whether it made the right analytical decisions. Data selection, the decision that accounts for 43\% of lost score (\S\ref{sec:results}), is the one a reference-free judge is least able to check.

\paragraph{With the reference, a judge adds cost but no new information.} Judge~3 works because it is given a description of the authors' figure, which is the same information the programmatic scorer compares against. Its high agreement shows that it recovers the programmatic verdict, not that it measures something the programmatic scorer misses. Adding it would change rankings little while bringing in the known weaknesses of model judges:
\begin{itemize}
\item \textbf{It is not reproducible.} A judge's score is not deterministic. The programmatic scorer has no model or network call in its path: re-scoring a recorded script returns the same score on every run, now and later.
\item \textbf{It can favor some models.} LLM judges are known to prefer outputs from their own model family \citep{zheng2023judging}. Here the judge would be grading figures from models in its own family as well as from other providers'.
\item \textbf{It gives one number, not a diagnosis.} The programmatic scorer attributes every lost point to a specific decision, which is what makes the analysis in \S\ref{sec:results} possible. A judge's overall score does not say which decision was wrong.
\item \textbf{It costs more on every evaluation.} Each scored episode would require a paid VLM call; the programmatic scorer runs locally for free.
\end{itemize}
The released scorer therefore uses no model-based judging.

\section{Validity Checks}
\label{sec:validity}

A score is useful only if it cannot be earned without doing the task fully and correctly. Table~\ref{tab:validity} lists each property, how we check it, and its scope.

\begin{table}[t]
\centering\small
\caption{Validity checks. ``Gate'' means a task failing the check is excluded from the release.}
\label{tab:validity}
\begin{tabular}{@{}p{3.3cm}p{9.0cm}p{3.0cm}@{}}
\toprule
Property & Check & Scope \\
\midrule
The agent cannot read the answer & Four static scans (\S\ref{sec:qa}). On the first 171-task release we also scanned every command and output across all 6{,}147 episodes: no reference spec, hidden task field or author code reached an agent. & Gate on full dataset; audited on first release \\
The scorer cannot be tampered with & Scoring re-runs the submitted script after the episode, so a saved image or printed number cannot stand in for a figure. On the first release, none of the 5{,}983 submitted scripts we could read imported the harness or patched matplotlib. & Enforced; audited on first release \\
A non-answer scores well below a real attempt & Lazy figures (every column, nothing, common chart) scored on every task; a floor too close to a real attempt fails. & Gate on full dataset \\
No credit for style or volume & Nothing cosmetic is read; extra series are charged in D6. & Scoring code \\
The score is deterministic & No model or network call in the scoring path; re-scoring is identical. & Measured \\
Every task can be solved & Each reference scores 100 against itself. An oracle told the authors' decisions must reach the solve threshold of 95. & Gate on full dataset \\
Tasks separate the models & Median per-task SD across the nine models is 16 points; 10 tasks have SD under 5. & Measured on full dataset \\
No hidden criteria & The prompt lists the decisions that are and are not scored. & Prompt \\
\bottomrule
\end{tabular}
\end{table}

\section{Results}
\label{sec:results}

\subsection{Setup}
We evaluate nine models, three attempts each on all 668 tasks, for 18{,}036 scored episodes. Hosted models run through their providers' APIs and open-weight models through OpenRouter, all on the same plain-text protocol. About 1\% of episodes ended on a provider error before the model submitted anything; we re-ran those and use the re-runs. An episode the model ended itself, by refusing or sending empty replies, scores 0.

We report the mean score over tasks with its standard error (the standard deviation of per-task scores divided by $\sqrt{n}$), a field-balanced mean that weights the 11 fields equally, the number of tasks solved on all three attempts, and cost per task at three attempts. Cost counts tokens from each transcript (characters $\div$ 4, with each turn re-sending the conversation so far) at the provider's list price on OpenRouter, with no caching or batch discount. Hidden reasoning tokens do not appear in transcripts, so costs for reasoning models are lower bounds.

\subsection{Overall}

\begin{table}[t]
\centering\small
\caption{Results on 668 tasks, three attempts each. Bal.: field-balanced mean. Solved: tasks where all three attempts score $\geq 95$. Cost: USD per task at three attempts (lower bound for reasoning models).}
\label{tab:main}
\setlength{\tabcolsep}{4pt}
\begin{tabular}{@{}lcccc@{}}
\toprule
Model & Mean $\pm$ SE & Bal. & Solved & Cost \\
\midrule
GPT-6 Astra & \textbf{58.0} $\pm$ 0.9 & \textbf{57.0} & 26 & 0.519 \\
Claude Opus 5 & 56.5 $\pm$ 0.7 & 56.2 & 1 & 0.435 \\
Claude Sonnet 5 & 56.1 $\pm$ 1.0 & 54.6 & \textbf{34} & 0.118 \\
GPT-5.5 & 55.9 $\pm$ 0.8 & 54.1 & 4 & 0.392 \\
GPT-5.1 & 51.3 $\pm$ 0.9 & 49.0 & 22 & 0.075 \\
gpt-oss-120b & 50.7 $\pm$ 1.0 & 48.3 & 27 & 0.008 \\
Qwen3.8-27B & 49.3 $\pm$ 1.0 & 45.9 & 12 & 0.042 \\
Gemma 4 31B & 44.1 $\pm$ 1.1 & 41.8 & 27 & 0.009 \\
Claude Haiku 4.5 & 31.8 $\pm$ 0.9 & 30.2 & 9 & 0.441 \\
\bottomrule
\end{tabular}
\end{table}

Table~\ref{tab:main} gives the main results. The best model averages 58.0, and no model solves more than 34 of 668 tasks on all three attempts. The top four models fall within 2.1 points. Paired by task, GPT-6 Astra leads Claude Opus 5 by 1.5 points (95\% CI 0.05--2.94, $p = 0.04$), Claude Sonnet 5 by 1.9 ($p = 0.02$) and GPT-5.5 by 2.1 ($p = 0.002$); Opus 5, Sonnet 5 and GPT-5.5 are not separable ($p \geq 0.38$ for every pair). In 2{,}000 task-level bootstrap resamples, Astra ranks first or second, the next three rank between second and fourth, GPT-5.1, gpt-oss-120b and Qwen3.8-27B rank between fifth and seventh, and Gemma 4 31B and Claude Haiku 4.5 hold eighth and ninth in every resample. 

\paragraph{Mean and solves rank differently.} Claude Opus 5 and
Claude Sonnet 5 have nearly the same mean score but very different solve counts (1 and 34). The difference is not near misses: Opus averages between 90 and 95 on only 12 tasks, against 39 for Sonnet. Opus earns partial credit consistently but rarely matches the authors' figure exactly, often because it adds panels or series the authors did not draw (Figure~\ref{fig:example}b). Sonnet matches exactly more often and misses badly more often. The solve count rewards exact matches and the mean rewards consistency, so we report
both and treat the mean as the primary metric.

\begin{figure}[t]
\centering
\includegraphics[width=0.62\textwidth]{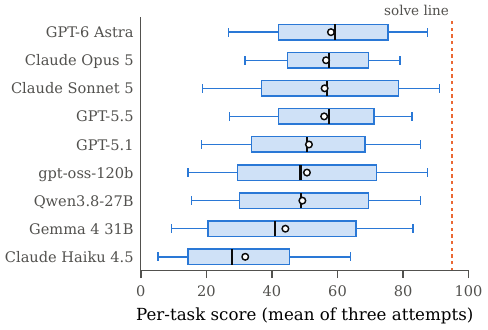}
\caption{Per-task score distributions. Boxes span the 25th--75th percentiles, whiskers the 10th--90th; the bar is the median and the open circle the mean. Every model's distribution spans most of the scale.}
\label{fig:dist}
\end{figure}

\subsection{Where scores are lost}

\begin{figure}[t]
\centering
\includegraphics[width=0.62\textwidth]{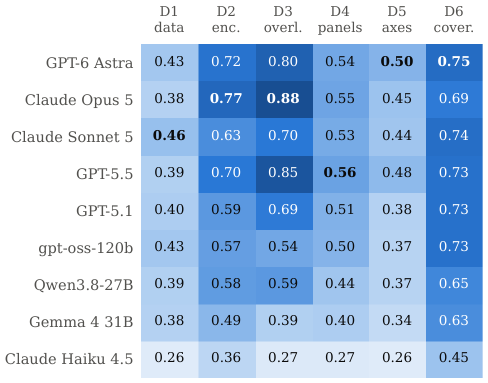}
\caption{Mean score on each decision over the attempts where it applies. Bold marks the best model per decision. Data selection carries the largest weight and has the lowest scores.}
\label{fig:components}
\end{figure}

Figure~\ref{fig:components} breaks scores down by decision. Data selection carries 37\% of the weight, and no model averages above 0.46 on it; Claude Sonnet 5 (0.46) and GPT-6 Astra (0.43) lead. Encoding and overlays separate the models more: Claude Opus 5 leads on both (0.77 and 0.88), and the bottom three models fall to 0.27--0.59 on overlays.

\begin{table}[t]
\centering\small
\caption{Share of all lost score across 18{,}036 episodes.}
\label{tab:loss}
\begin{tabular}{@{}lr@{}}
\toprule
Source of lost score & Share \\
\midrule
D1 Data selection: wrong subset or aggregation & 43\% \\
No figure: script crashed or never written (2{,}218 ep.) & 21\% \\
D2 Encoding: wrong chart type or axis roles & 14\% \\
D5 Axis transforms & 8\% \\
D4 Panel structure & 6\% \\
D3 Overlays & 4\% \\
D6 Series coverage & 4\% \\
\bottomrule
\end{tabular}
\end{table}

Table~\ref{tab:loss} attributes all lost score. Choosing the wrong data accounts for 43\%, more than any other cause. The next largest is not an analytical error: 21\% of lost score comes from 2{,}218 episodes that produced no figure, because the script crashed, drew nothing, or was never written to the submission path. We observed the following recurring failures:
\begin{itemize}
\item \textbf{Wrong data:} the right series with the wrong filter, subset or aggregation; a time series reduced to a single average; plotting conditions or runs the authors left out; dropping a condition the authors plotted.
\item \textbf{Different encoding:} a different mark type; stacking bars the authors grouped, or joining points they left separate; dropping the colour mapping that distinguishes conditions.
\item \textbf{Missing overlays:} omitted error bars or confidence bands; an omitted fitted or reference line that the claim is read against.
\item \textbf{Different panels:} one comparison split across panels so the series no longer share axes; the authors' panels merged into one crowded plot; panels dropped.
\item \textbf{Different scales:} an added log scale; a linear scale where the authors used log; shared limits where the authors scaled panels separately, or the reverse.
\item \textbf{Incomplete:} ending without submitting; drawing the figure in a scratch command but never writing it to \texttt{make\_figure.py}; a script that crashes or draws nothing.
\end{itemize}

\subsection{By field}
Table~\ref{tab:fields} breaks scores down by field. Per-field means
are noisy: the median standard error ranges from 1.7 points in the
two largest fields to 7.4 in chemistry, and in no field is the
top-scoring model separable from the runner-up ($p > 0.05$ for every
field, paired by task). Per-field rankings should therefore not be
read as field-specific strengths.

\begin{table}[t]
\centering\small
\caption{Mean score by field. SE: median standard error of a model's
field mean. In no field is the top-scoring model separable from the
runner-up ($p > 0.05$, paired by task);
Appendix~\ref{app:fieldse} gives each model's standard error.}
\label{tab:fields}
\setlength{\tabcolsep}{4.5pt}
\begin{tabular}{@{}lrrccccccccc@{}}
\toprule
Field & $n$ & SE & Astra & Opus 5 & Sonnet 5 & GPT-5.5 & GPT-5.1
  & oss-120b & Qwen3.8 & Gemma 4 & Haiku 4.5 \\
\midrule
Physics & 203 & 1.8 & 61 & 58 & 59 & 59 & 54 & 55 & 52 & 48 & 35 \\
ML \& systems & 203 & 1.7 & 53 & 55 & 53 & 53 & 48 & 45 & 48 & 40 & 30 \\
Biology & 80 & 3.0 & 62 & 56 & 58 & 57 & 57 & 59 & 53 & 51 & 34 \\
Ecology \& evolution & 40 & 3.0 & 64 & 54 & 61 & 55 & 54 & 57 & 49 & 51 & 34 \\
Materials science & 37 & 3.7 & 61 & 59 & 55 & 58 & 49 & 48 & 41 & 45 & 32 \\
Neuroscience & 30 & 4.5 & 59 & 53 & 55 & 56 & 50 & 52 & 47 & 42 & 27 \\
Earth \& climate & 23 & 4.6 & 55 & 57 & 52 & 50 & 43 & 43 & 49 & 30 & 26 \\
Astrophysics & 21 & 5.2 & 55 & 59 & 56 & 59 & 47 & 46 & 49 & 36 & 31 \\
Chemistry & 15 & 7.4 & 62 & 64 & 61 & 58 & 53 & 50 & 53 & 48 & 33 \\
Clinical informatics & 8 & 6.0 & 46 & 44 & 42 & 44 & 34 & 34 & 36 & 35 & 25 \\
Medical imaging & 8 & 6.5 & 50 & 60 & 50 & 46 & 48 & 42 & 27 & 35 & 26 \\
\bottomrule
\end{tabular}
\end{table}

\subsection{Which tasks separate the models}

\begin{figure}[t]
\centering
\includegraphics[width=0.62\textwidth]{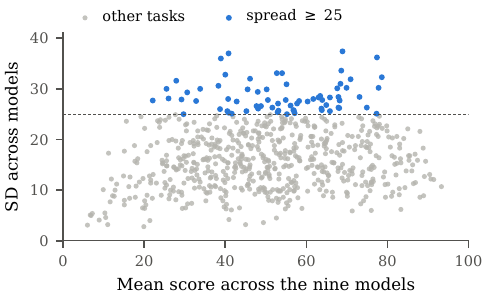}
\caption{Each of the 668 tasks by its mean score across models and the spread (SD) across models.}
\label{fig:scatter}
\end{figure}

Figure~\ref{fig:scatter} plots every task by difficulty and by how much the models disagree on it. Most tasks separate the models: the median task's scores vary by 16 points across models, and only 10 tasks vary by less than 5. The 70 tasks that vary by 25 points or more drive the largest differences in the ranking. On the hardest tasks, every model scores low, so these tasks separate the models the least. They show where all current models fall short. Per-task scores are moderately correlated across models (pairwise Pearson $r$ from 0.22 to 0.82, median 0.58), so difficulty is largely a property of the
task rather than of one model family.

\subsection{Cost}

\begin{figure}[t]
\centering
\includegraphics[width=0.62\textwidth]{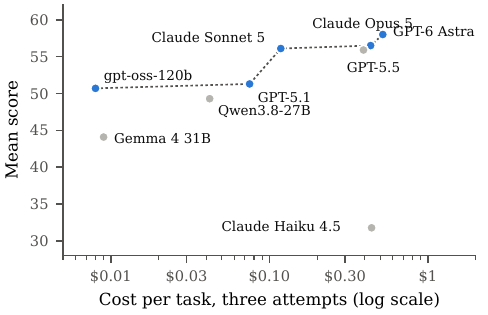}
\caption{Mean score against cost per task. Blue points and the dotted line mark models that no other model beats on both cost and score.}
\label{fig:cost}
\end{figure}

Five models form the cost--score frontier (Figure~\ref{fig:cost}): gpt-oss-120b, GPT-5.1, Claude Sonnet 5, Claude Opus 5 and GPT-6 Astra. Claude Sonnet 5 is within 2 points of the top at less than a quarter of its cost, and gpt-oss-120b reaches 50.7 at under one cent per task.

\section{Discussion and Limitations}
\label{sec:limits}

\paragraph{One reference per task.} Scientific figures admit more than one defensible design. We score against the authors' figure because it is the only design we can attribute to a domain expert's judgment, and we soften the consequences by not reading style, giving partial credit for near-equivalent encodings, and charging additions less than omissions. Some correct-but-different figures still lose points; in Figure~\ref{fig:example}, Astra's 15-panel layout is legible but makes the within-family comparison harder, and the scorer charges it accordingly. The expert review (\S\ref{sec:experts}) is our check on whether the weights match how scientists rank such differences.

\paragraph{Field balance.} ML \& systems and physics hold 60\% of the tasks, reflecting the papers that survive the harvest. These fields publish heavily on arXiv and also tend to release runnable plotting code and data under permissive licenses; we have not separated the two effects. The field-balanced mean is the better summary for cross-field comparison. Medical imaging and clinical informatics, with 8 tasks each, do not support per-field ranking.

\paragraph{Curation models.} Task construction uses Claude Sonnet 5, and the measured suite's oracle and blind episodes use Claude Opus 5 and Claude Sonnet 5; both are also evaluated. The suite selects tasks on whether scores \emph{vary} across attempts and whether an oracle \emph{can} solve them, not on whether these models score well, but we cannot rule out a selection effect in either direction.

\paragraph{Serving configuration.} In earlier runs, the same open weights served at bf16 on local vLLM and at fp8 through a gateway differed by 9.1 points, more than the spread among the top four models. Results for open-weight models depend on the serving stack and will not match unless the stack does.

\paragraph{Solve criterion.} We originally counted a task as solved if any one of three attempts reached 95. That rule rewarded variance: across models the best-of-three count correlated with how much a model's attempts varied ($r = +0.44$), and on the first release it credited Claude Haiku 4.5, the lowest-scoring and most erratic model, with twice the solves of GPT-6 Astra. Requiring all three attempts reduced that correlation to $-0.17$. The stricter rule has its own
cost: it gives no credit for close attempts, so a model that is
consistently good but rarely exact can solve few tasks despite a
high mean. The solve count should therefore be read alongside the mean, not in place of it.

\paragraph{Scope.} The benchmark tests a single step of a scientific workflow, uses matplotlib only, and gives the agent data that already exists. It does not test whether an agent would run the right analysis to produce that data, or choose which claim is worth a figure.

\paragraph{Availability.} The benchmark tasks, reference specs and scorer are available for evaluation on request from the corresponding author.

\section{Conclusion}
\bench{} measures whether an agent can turn a scientific dataset into the figure its authors drew, given only the data and the claim. Across nine models the best averages 58 out of 100, and the dominant failure is analytical, not graphical: choosing the wrong rows or aggregation accounts for 43\% of lost score. The curation pipeline that produces these tasks is itself a finding: only about 1\% of candidate papers shipped figure code that runs on released data and produces a parseable figure, and most rejections trace to papers publishing their methods but not their analysis.

\section*{Licensing and Author Consent}
Every task is built from a repository released under a permissive license, re-checked at release for each task's shipped files (\S\ref{sec:harvest}). Each task records its source repository, pinned commit and copyright holder. The authors who reviewed tasks did so under a written feedback agreement and were compensated for their time.

\bibliography{references}

@inproceedings{yang2024matplotagent,
  title     = {{MatPlotAgent}: Method and Evaluation for {LLM}-Based Agentic Scientific Data Visualization},
  author    = {Yang, Zhiyu and Zhou, Zihan and Wang, Shuo and Cong, Xin and Han, Xu and Yan, Yukun and Liu, Zhenghao and Tan, Zhixing and Liu, Pengyuan and Yu, Dong and Liu, Zhiyuan and Shi, Xiaodong and Sun, Maosong},
  booktitle = {Findings of the Association for Computational Linguistics: ACL 2024},
  year      = {2024},
  note      = {arXiv:2402.11453}
}

@article{wu2024plot2code,
  title   = {{Plot2Code}: A Comprehensive Benchmark for Evaluating Multi-modal Large Language Models in Code Generation from Scientific Plots},
  author  = {Wu, Chengyue and Ge, Yixiao and Guo, Qiushan and Wang, Jiahao and Liang, Zhixuan and Lu, Zeyu and Shan, Ying and Luo, Ping},
  journal = {arXiv preprint arXiv:2405.07990},
  year    = {2024}
}

@inproceedings{shi2025chartmimic,
  title     = {{ChartMimic}: Evaluating {LMM}'s Cross-Modal Reasoning Capability via Chart-to-Code Generation},
  author    = {Shi, Chufan and Yang, Cheng and Liu, Yaxin and Shui, Bo and Wang, Junjie and Jing, Mohan and Xu, Linran and Zhu, Xinyu and Li, Siheng and Zhang, Yuxiang and Liu, Gongye and Nie, Xiaomei and Cai, Deng and Yang, Yujiu},
  booktitle = {International Conference on Learning Representations},
  year      = {2025},
  note      = {arXiv:2406.09961}
}

@article{chen2024viseval,
  title   = {{VisEval}: A Benchmark for Data Visualization in the Era of Large Language Models},
  author  = {Chen, Nan and Zhang, Yuge and Xu, Jiahang and Ren, Kan and Yang, Yuqing},
  journal = {IEEE Transactions on Visualization and Computer Graphics},
  year    = {2025},
  note    = {arXiv:2407.00981}
}

@inproceedings{luo2021nvbench,
  title     = {Synthesizing Natural Language to Visualization ({NL2VIS}) Benchmarks from {NL2SQL} Benchmarks},
  author    = {Luo, Yuyu and Tang, Nan and Li, Guoliang and Chai, Chengliang and Li, Wenbo and Qin, Xuedi},
  booktitle = {Proceedings of the 2021 International Conference on Management of Data (SIGMOD)},
  year      = {2021}
}

@inproceedings{lai2023ds1000,
  title     = {{DS-1000}: A Natural and Reliable Benchmark for Data Science Code Generation},
  author    = {Lai, Yuhang and Li, Chengxi and Wang, Yiming and Zhang, Tianyi and Zhong, Ruiqi and Zettlemoyer, Luke and Yih, Wen-tau and Fried, Daniel and Wang, Sida and Yu, Tao},
  booktitle = {International Conference on Machine Learning},
  year      = {2023}
}

@inproceedings{chen2025scienceagentbench,
  title     = {{ScienceAgentBench}: Toward Rigorous Assessment of Language Agents for Data-Driven Scientific Discovery},
  author    = {Chen, Ziru and Chen, Shijie and Ning, Yuting and Zhang, Qianheng and Wang, Boshi and Yu, Botao and Li, Yifei and Liao, Zeyi and Wei, Chen and Lu, Zitong and Dey, Vishal and Xue, Mingyi and Baker, Frazier N. and Burns, Benjamin and Adu-Ampratwum, Daniel and Huang, Xuhui and Ning, Xia and Gao, Song and Su, Yu and Sun, Huan},
  booktitle = {International Conference on Learning Representations},
  year      = {2025},
  note      = {arXiv:2410.05080}
}

@article{siegel2024corebench,
  title   = {{CORE-Bench}: Fostering the Credibility of Published Research Through a Computational Reproducibility Agent Benchmark},
  author  = {Siegel, Zachary S. and Kapoor, Sayash and Nadgir, Nitya and Stroebl, Benedikt and Narayanan, Arvind},
  journal = {arXiv preprint arXiv:2409.11363},
  year    = {2024}
}

@article{starace2025paperbench,
  title   = {{PaperBench}: Evaluating {AI}'s Ability to Replicate {AI} Research},
  author  = {Starace, Giulio and Jaffe, Oliver and Sherburn, Dane and Aung, James and Chan, Jun Shern and Maksin, Leon and Dias, Rachel and Mays, Evan and Kinsella, Benjamin and Thompson, Wyatt and Heidecke, Johannes and Glaese, Amelia and Patwardhan, Tejal},
  journal = {arXiv preprint arXiv:2504.01848},
  year    = {2025}
}

@inproceedings{zheng2023judging,
  title     = {Judging {LLM}-as-a-Judge with {MT-Bench} and {Chatbot Arena}},
  author    = {Zheng, Lianmin and Chiang, Wei-Lin and Sheng, Ying and Zhuang, Siyuan and Wu, Zhanghao and Zhuang, Yonghao and Lin, Zi and Li, Zhuohan and Li, Dacheng and Xing, Eric P. and Zhang, Hao and Gonzalez, Joseph E. and Stoica, Ion},
  booktitle = {Advances in Neural Information Processing Systems},
  year      = {2023}
}

@article{cleveland1984graphical,
  title   = {Graphical Perception: Theory, Experimentation, and Application to the Development of Graphical Methods},
  author  = {Cleveland, William S. and McGill, Robert},
  journal = {Journal of the American Statistical Association},
  volume  = {79},
  number  = {387},
  pages   = {531--554},
  year    = {1984}
}

@book{tufte1983visual,
  title     = {The Visual Display of Quantitative Information},
  author    = {Tufte, Edward R.},
  publisher = {Graphics Press},
  year      = {1983}
}

@article{weissgerber2015beyond,
  title   = {Beyond Bar and Line Graphs: Time for a New Data Presentation Paradigm},
  author  = {Weissgerber, Tracey L. and Milic, Natasa M. and Winham, Stacey J. and Garovic, Vesna D.},
  journal = {PLoS Biology},
  volume  = {13},
  number  = {4},
  pages   = {e1002128},
  year    = {2015}
}

@book{wilkinson2005grammar,
  title     = {The Grammar of Graphics},
  author    = {Wilkinson, Leland},
  publisher = {Springer},
  edition   = {2nd},
  year      = {2005}
}

\newpage
\appendix

\section{Anatomy of a Task}
\label{app:anatomy}

Every file for \texttt{blockchain\_iot\_trust/f1\_evolution}, from \texttt{blockchain-iot-trust} (arXiv 2512.22860, MIT license).

\begin{center}\small
\begin{tabular}{@{}llrp{8.5cm}@{}}
\toprule
File & Visible to & Size & Contents \\
\midrule
\texttt{workspace/make\_figure.py} & agent & 425 B & Loads the table and saves a figure. Which runs, which panels and how many lines go in each are left open. \\
\texttt{workspace/data/SCHEMA.md} & agent & 4.3 KB & Every column and value defined, including what each attack family does. Names no chart, axis or aggregation. \\
\texttt{workspace/data/episode\_metrics.csv} & agent & 92 KB & 2{,}100 rows $\times$ 10 columns; 36 runs, one row per training episode. \\
\texttt{task.yaml} & claim only & 3.8 KB & Claim, provenance, license, and the curator's notes on decisions exercised. \\
\texttt{reference\_spec.json} & grader only & 124 KB & The authors' figure as a structured spec: five panels, fifteen lines, one activation line, every plotted value. \\
\bottomrule
\end{tabular}
\end{center}

\paragraph{Starter script.}
\begin{verbatim}
"""Write your figure here, then save it as figure.png.
Read data/SCHEMA.md for the column layout.
matplotlib is the only plotting library available; numpy and pandas are too.
"""
import matplotlib
matplotlib.use("Agg")
import matplotlib.pyplot as plt
import numpy as np
import pandas as pd
data = pd.read_csv("data/episode_metrics.csv")
# ... build the figure ...
plt.savefig("figure.png", dpi=150, bbox_inches="tight")
\end{verbatim}

\paragraph{Schema (excerpt).} A run is one simulated blockchain-IoT network trained end to end, identified by \texttt{nodes}, \texttt{episode\_budget}, \texttt{agent} and \texttt{attack}. \texttt{nodes} is 10 or 16; the 16-node network is the study's reference configuration, and every number quoted from these runs is measured there. \texttt{episode\_budget} is 50 or 100. \texttt{agent} is one of RL (tabular Q-learning), DRL (Dueling Double DQN) or MARL (multi-agent RL with parameter sharing). \texttt{attack} is one of five families, with 30\% of nodes malicious in every run: NMA (naive), CRA (collusive rumor), AAA (adaptive adversarial), BFI (Byzantine fault injection) and TDP (time-delayed poisoning, in which malicious nodes behave honestly for 25 episodes, then activate together). The remaining columns are \texttt{steps\_per\_episode}, \texttt{episode}, \texttt{cumulative\_reward}, \texttt{f1\_score}, \texttt{blockchain\_length} and \texttt{throughput}.

\paragraph{Task file (excerpt).}
\begin{verbatim}
id: blockchain_iot_trust/f1_evolution
field: ml-systems
source:
  code_url: https://github.com/soham-padia/blockchain-iot-trust
  script: generate_paper_figures.py
  published_panel: f1_evolution_all.png
claim: >
  Using the data in data/, produce one figure supporting this claim: at 16
  nodes, detection depends far more on the attack family than on training
  time; time-delayed poisoning collapses RL, DRL and MARL alike once its
  sleepers activate.
rubric_dimensions_exercised:
- the five attack families kept apart rather than pooled or overlaid into
  one set of axes, since the claim is that behaviour differs between them
- all three defenders drawn inside every attack family, including the two
  that behave identically under Byzantine fault injection
- the 10-node sweep supplied but not drawn
- cumulative_reward, blockchain_length and throughput supplied but not drawn
license:
  spdx: MIT
  holder: Copyright (c) 2025 Soham Padia, Dhananjay Vaidya, Ramchandra Mangrulkar
\end{verbatim}

\paragraph{Reference spec (excerpt).} Six axes in a $2\times3$ grid, the sixth empty, no shared axes. First values of the first panel's marks:
\begin{verbatim}
"n_axes": 6, "n_panels": 6,
"title": "NMA Attack", "ylim": [0.0, 1.05], "shares_y": [],
{"kind": "line", "family": "series", "label": "RL",
 "y": [0.43, 0.64, 0.92, 0.92, 0.92, 0.56, 0.92, 0.85, 0.79, 0.44, ...]}
{"kind": "line", "family": "series", "label": "DRL",
 "y": [0.83, 1.00, 1.00, 1.00, 0.73, 0.85, 0.68, 0.85, 0.85, 0.92, ...]}
...
# time-delayed poisoning panel, activation line:
{"kind": "fit", "family": "overlay", "x": [25.0, 25.0], "y": [0.0, 1.0]}
\end{verbatim}

\section{Scoring the Example Task}
\label{app:rubric}

The three model figures in Figure~\ref{fig:example} lose points on different decisions (Table~\ref{tab:example}):
\begin{itemize}
\item \textbf{Claude Opus 5, 90.7 (Figure~\ref{fig:example}b).} It matches the authors' panel structure and draws the activation line, but layers the 50-episode poisoning runs onto the 100-episode ones and adds a summary panel the authors did not draw. Both add series that are not in the reference, so it loses points on data selection (D1: 0.77) and series coverage (D6: 0.87).
\item \textbf{GPT-6 Astra, 82.6 (Figure~\ref{fig:example}c).} It plots exactly the authors' 15 series and nothing else (D1, D6: 1.00). But it gives each series its own panel, so the three defenders no longer share axes within an attack family (D4: 0.26), and it ties all 15 panels to one $y$-axis where the authors set limits per panel (D5: 0.00; every scale is linear, so the shared-limits check is the only part of D5 scored).
\item \textbf{GPT-5.5, 56.3 (Figure~\ref{fig:example}d).} It averages four of the five attack families over windows of episodes. That removes the per-episode trajectories the claim is about, which costs data selection (D1: 0.29) and encoding, since the averaged points no longer form the authors' lines (D2: 0.57).
\end{itemize}

The table below gives the full line-by-line comparison for GPT-6 Astra.

\begin{center}\small
\begin{tabular}{@{}p{2.2cm}p{4.0cm}p{4.2cm}p{4.2cm}r@{}}
\toprule
Decision ($w$) & Compared & Authors' figure & GPT-6 Astra & Lost \\
\midrule
D1 (0.37) & Per paired line: distribution of $x$, $y$; $y$ aligned by $x$ & 15 lines: 3 defenders $\times$ 5 families, 16 nodes; 50-episode runs except TDP (100) & Exactly those 15 lines, nothing else & 0 \\
D2 (0.21) & Mark type; column on each axis & Lines; episode on $x$, F1 on $y$ & Lines with point markers (style); same axes & 0 \\
D3 (0.15) & Error bars, fits, reference lines, significance & One vertical line at episode 25 in the TDP panel & Dashed line at 25.5 in each TDP panel; shading not read & 0 \\
D4 (0.10) & Panel count, insets, grid & 6 panels in $2\times3$, one per family, defenders share axes & 15 panels in $3\times5$, one per defender per family & $-7.4$ \\
D5 (0.10) & Scales; shared limits & Linear; per-panel limits & Linear; all 15 panels share one $y$-axis & $-10.0$ \\
D6 (0.07) & Recall and precision over series & 15 lines & 15 present, none extra & 0 \\
\midrule
Total & & & & 82.6 \\
\bottomrule
\end{tabular}
\end{center}
The score was identical on all three attempts and was reproduced exactly when re-scored with the release scorer.

\section{Field Composition}
\label{app:fields}

Fields are taken from each task's \texttt{task.yaml}, with two duplicate labels merged (neuroscience into computational neuroscience; bioinformatics into computational biology). Table~\ref{tab:fields} lists the 11 fields and task counts: physics 203, ML \& systems 203, biology 80, ecology \& evolution 40, materials science 37, neuroscience 30, earth \& climate 23, astrophysics 21, chemistry 15, clinical informatics 8, medical imaging 8.

\section{Every Task, by Field}
\label{app:pertask}

\begin{figure}[h]
\centering
\includegraphics[width=\textwidth]{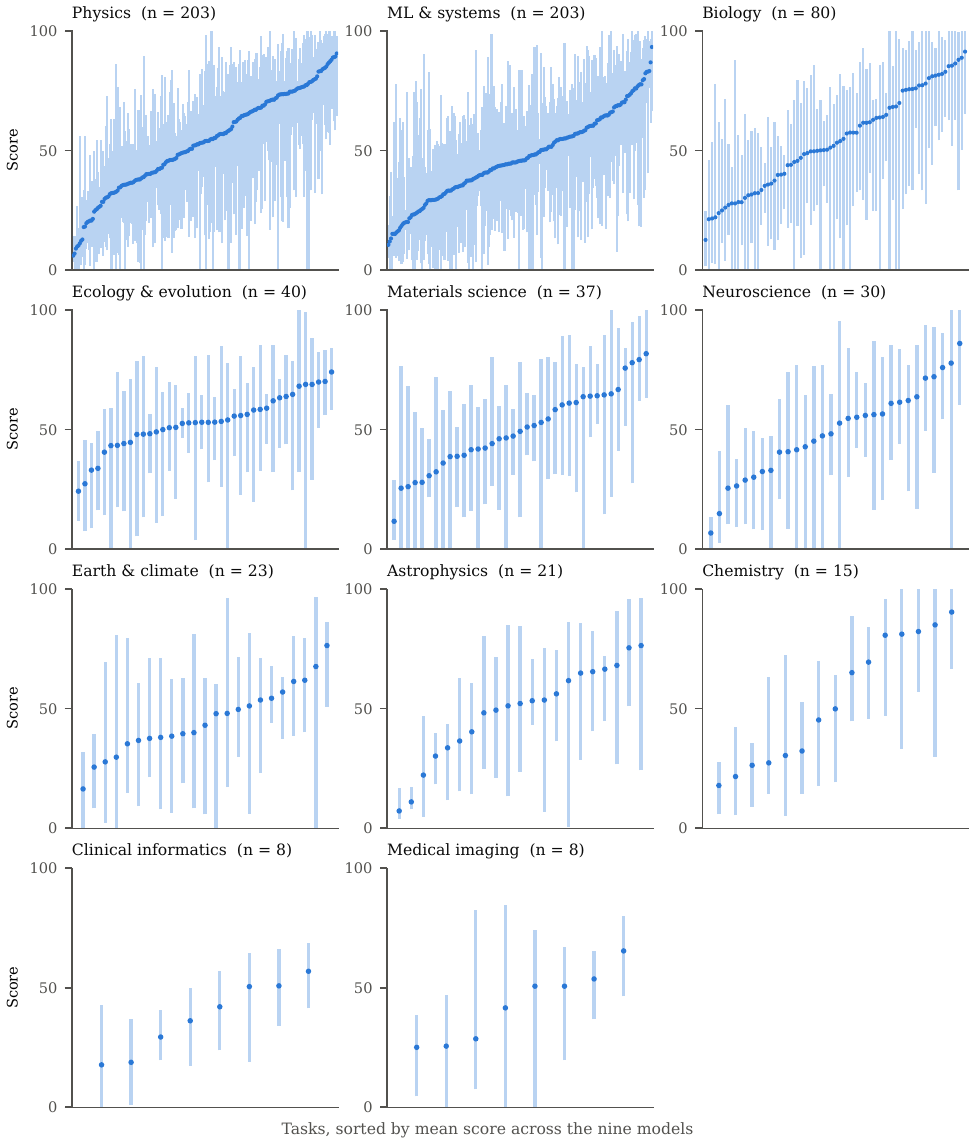}
\caption{Every task by field. Dots are the mean score across the nine models; bars span the lowest to the highest model score.}
\label{fig:pertask}
\end{figure}

Figure~\ref{fig:pertask} shows every task in the benchmark, grouped by field. Within each field, tasks are sorted by their mean score across the nine models; the bar spans the lowest to the highest model score on that task. Every field contains tasks across the full range of difficulty, and the spread between models is similar from field to field, so no single field drives the overall ranking.

\section{Per-Field Scores with Standard Errors}
\label{app:fieldse}

Table~\ref{tab:fieldse} gives each model's mean score in each field
with its standard error (standard deviation of per-task scores
divided by $\sqrt{n}$).

\begin{table}[h]
\centering
\caption{Mean score $\pm$ standard error by field.}
\label{tab:fieldse}
\resizebox{\textwidth}{!}{%
\begin{tabular}{@{}lrccccccccc@{}}
\toprule
Field & $n$ & Astra & Opus 5 & Sonnet 5 & GPT-5.5 & GPT-5.1
  & oss-120b & Qwen3.8 & Gemma 4 & Haiku 4.5 \\
\midrule
Physics & 203 & 61\,$\pm$\,1.6 & 58\,$\pm$\,1.3 & 59\,$\pm$\,1.9
  & 59\,$\pm$\,1.4 & 54\,$\pm$\,1.7 & 55\,$\pm$\,2.0 & 52\,$\pm$\,1.9
  & 48\,$\pm$\,2.0 & 35\,$\pm$\,1.8 \\
ML \& systems & 203 & 53\,$\pm$\,1.7 & 55\,$\pm$\,1.4 & 53\,$\pm$\,1.8
  & 53\,$\pm$\,1.5 & 48\,$\pm$\,1.7 & 45\,$\pm$\,1.8 & 48\,$\pm$\,1.6
  & 40\,$\pm$\,1.8 & 30\,$\pm$\,1.5 \\
Biology & 80 & 62\,$\pm$\,2.4 & 56\,$\pm$\,2.1 & 58\,$\pm$\,3.4
  & 57\,$\pm$\,2.2 & 57\,$\pm$\,2.8 & 59\,$\pm$\,3.2 & 53\,$\pm$\,3.2
  & 51\,$\pm$\,3.5 & 34\,$\pm$\,3.0 \\
Ecology \& evolution & 40 & 64\,$\pm$\,2.3 & 54\,$\pm$\,2.1 & 61\,$\pm$\,3.1
  & 55\,$\pm$\,3.0 & 54\,$\pm$\,2.4 & 57\,$\pm$\,2.9 & 49\,$\pm$\,3.6
  & 51\,$\pm$\,3.6 & 34\,$\pm$\,3.1 \\
Materials science & 37 & 61\,$\pm$\,2.9 & 59\,$\pm$\,2.8 & 55\,$\pm$\,3.9
  & 58\,$\pm$\,3.2 & 49\,$\pm$\,3.7 & 48\,$\pm$\,4.1 & 41\,$\pm$\,4.9
  & 45\,$\pm$\,3.8 & 32\,$\pm$\,3.6 \\
Neuroscience & 30 & 59\,$\pm$\,4.5 & 53\,$\pm$\,2.6 & 55\,$\pm$\,5.1
  & 56\,$\pm$\,3.6 & 50\,$\pm$\,4.1 & 52\,$\pm$\,4.7 & 47\,$\pm$\,4.6
  & 42\,$\pm$\,5.3 & 27\,$\pm$\,4.5 \\
Earth \& climate & 23 & 55\,$\pm$\,4.6 & 57\,$\pm$\,3.0 & 52\,$\pm$\,4.9
  & 50\,$\pm$\,4.6 & 43\,$\pm$\,4.9 & 43\,$\pm$\,4.3 & 49\,$\pm$\,5.1
  & 30\,$\pm$\,4.7 & 26\,$\pm$\,3.4 \\
Astrophysics & 21 & 55\,$\pm$\,6.0 & 59\,$\pm$\,4.9 & 56\,$\pm$\,5.7
  & 59\,$\pm$\,4.6 & 47\,$\pm$\,5.1 & 46\,$\pm$\,5.2 & 49\,$\pm$\,5.2
  & 36\,$\pm$\,5.7 & 31\,$\pm$\,3.5 \\
Chemistry & 15 & 62\,$\pm$\,5.9 & 64\,$\pm$\,5.8 & 61\,$\pm$\,8.1
  & 58\,$\pm$\,7.1 & 53\,$\pm$\,7.4 & 50\,$\pm$\,9.1 & 53\,$\pm$\,8.3
  & 48\,$\pm$\,9.4 & 33\,$\pm$\,6.2 \\
Clinical informatics & 8 & 46\,$\pm$\,3.9 & 44\,$\pm$\,5.4 & 42\,$\pm$\,7.6
  & 44\,$\pm$\,6.0 & 34\,$\pm$\,5.5 & 34\,$\pm$\,5.2 & 36\,$\pm$\,7.8
  & 35\,$\pm$\,7.7 & 25\,$\pm$\,6.6 \\
Medical imaging & 8 & 50\,$\pm$\,4.5 & 60\,$\pm$\,5.3 & 50\,$\pm$\,10.1
  & 46\,$\pm$\,6.3 & 48\,$\pm$\,6.5 & 42\,$\pm$\,8.1 & 27\,$\pm$\,10.8
  & 35\,$\pm$\,6.7 & 26\,$\pm$\,5.1 \\
\bottomrule
\end{tabular}}
\end{table}

\end{document}